\documentclass[sigconf, 10pt]{acmart}
\usepackage{array}
\usepackage{enumitem}
\usepackage{threeparttable}
\usepackage{tabularx}
\usepackage{subcaption}
\usepackage{booktabs}
\usepackage{multicol}
\usepackage{booktabs}
\usepackage{makecell}
\usepackage{multirow}
\usepackage[outline]{contour}
\usepackage{graphicx}
\usepackage{enumitem}
\usepackage[table]{xcolor}

\newcolumntype{L}[1]{>{\raggedright\arraybackslash}p{#1}}
\newcolumntype{Y}{>{\raggedright\arraybackslash}X}
\AtBeginDocument{%
  }

\usepackage{etoolbox}

\makeatletter
\patchcmd{\thebibliography}
  {\setlength{\itemsep}{\bibitemsep}}
  {\setlength{\itemsep}{0pt}}
  {}{}
\makeatother

\AtBeginEnvironment{thebibliography}{%
  \setlength{\parskip}{0pt}%
  \setlength{\parsep}{0pt}%
}
\setcopyright{acmlicensed}
\copyrightyear{2018}
\acmYear{2018}
\acmDOI{XXXXXXX.XXXXXXX}
\acmConference[Conference acronym 'XX]{Make sure to enter the correct
  conference title from your rights confirmation email}{June 03--05,
  2018}{Woodstock, NY}
\acmISBN{978-1-4503-XXXX-X/2018/06}

\begin{document}

\title{GOPHERS: UWB-Enabled Soil Compaction Estimation via Classical Machine Learning}

\author{%
Maansa Krovvidi, Jake Lee, David Glover, Eric Vetha, Colleen Josephson}
\authornote{Maansa Krovvidi and Jake Lee are co-first authors.}

\affiliation{%
  \institution{University of California, Santa Cruz}
  \city{Santa Cruz}
  \state{California}
  \country{USA}
}

\email{%
  \{mkrovvid, jlee211, dgglover, evetha, cojoseph\}@ucsc.edu
}
\renewcommand{\shortauthors}{Krovvidi et al.}

\begin{abstract}
    Soil compaction, often quantified as soil bulk density (SBD), is a significant challenge in modern agriculture, leading to notable costs for farmers and society.
    SBD can be quantified wirelessly using radar measurements, but current approaches are bulky and often require near-contact operation, making farm-scale sensing applications difficult and motivating the development of a more practical sensing framework. 
    This work presents \textbf{GOPHERS}, a SBD-sensing system that combines a commodity ultrawideband (UWB) radar with a regression-based machine-learning model to map radar backscatter changes to subsurface compaction while investigating the role of volumetric water content (VWC) in predictive performance.
    By evaluating models on three field soil conditions against two principled baselines, we perform preliminary tests of in-situ model consistency, an underexplored topic in radar-based soil compaction sensing research.
    Our model generally outperforms the principled baselines, achieving a 17-28\% lower RMSE on fields with the same soil type as the training data and 27\% lower RMSE on a field with a different soil type.
    While our model may pick up on SBD-indicative signals from VWC when it lies within ranges seen in active agricultural settings in our study, the effect of VWC in a fallow plot displays anomalous behavior that must be studied further.
    All zero-shot transfer results indicate a promising approach to UWB-based SBD sensing, but evaluation with a larger, diverse dataset is required before conclusions about model generalization can be made.
    GOPHERS establishes a practical foundation for a field-deployable soil health monitoring system using low-cost radar and data-driven inference. 
\end{abstract}



\received{\today}
\received[revised]{\today}
\received[accepted]{\today}

\maketitle

{
    \setlength{\tabcolsep}{3pt}
    \renewcommand{\arraystretch}{.5}
    \begin{table*}[ht]
    \centering
    \begin{threeparttable}
    \caption{Comparison of practical considerations related to radar-based soil compaction sensing}
    \label{tab:compaction_sensing}
    
    \begin{tabularx}{\textwidth}{
        L{4.4cm}   
        L{1.70cm}  
        L{1.45cm}  
        L{1.40cm}  
        L{2.65cm}  
        L{1.95cm}  
        L{3.00cm}  
    }
    \toprule
    \textbf{Related Work} & \textbf{Power} & \textbf{Cost} & \textbf{Weight} & \textbf{Dist. From Ground} & \textbf{Cross-site Test} & 
    \textbf{Dataset}\newline\textbf{(Scans / GT)}\\
    \midrule

    \textcolor{green!60!black}{GOPHERS (Ours)} &
    
    \textcolor{green!60!black}{0.45 W~\cite{Josephson2019}} &
    \textcolor{green!60!black}{\$4,000} & 
    \textcolor{green!60!black}{0.65 kg} &
    \textcolor{green!60!black}{Hybrid}\tnote{1} &
    \textcolor{green!60!black}{Yes} &
    \textcolor{green!60!black}{91 / 59} \\
    \midrule
    
    Wave Velocity Correlation~\cite{wang2016experimental} &
    
    \href{https://www.cbrnetechindex.com/Print/4724/sensors-and-software-inc/noggin-series}{8 W} &
    \href{https://www.cbrnetechindex.com/Print/4724/sensors-and-software-inc/noggin-series}{\$29,500} & 
    3 kg &
    
    Near Contact &
    Partial\tnote{2} &
    11 / 33\\
    \midrule
    
    GPR + EMI~\cite{2024Pathirana-EMIxGPRCompaction} &
    
    \href{https://www.lithogen.ca/PDF/pulseEKKO-Brochure_2022.pdf}{1.2 W} &
    >\href{https://www.kwipped.com/rentals/environmental-testing/ground-penetrating-radar/428}{\$13,400} & 
    >3.6 kg &
    
    Near Contact &
    No &
    36 / 36\\
    \midrule
    
    Soil Traffic Study~\cite{akinsunmade2021gpr} &
    
    - &
    \href{https://indotechequipment.com/brands/Mala.html}{\$10,751} &
    4.5 kg &
    
    Near Contact &
    No &
    - \\
    \midrule
    
    DL Levee Compaction~\cite{alzubaidi2024reliable} &
    
    \href{https://www.geophysical.com/products/sir-30}{120 W} & 
    \href{https://dotsurveying.com/ground-penetrating-radar/gssi-sir-30-gpr-4-channel-gssi-50400s-400mhz-antennas}{\$15,500} &
    8.1 kg &
    
    Near Contact &
    No &
    1256 / n/a\tnote{3}
    \\
    \midrule
    
    Subgrade Density Est.~\cite{abdelmawla2020application} &
    
    \href{https://www.geophysical.com/products/sir-30}{120 W} & 
    \href{https://dotsurveying.com/ground-penetrating-radar/gssi-sir-30-gpr-4-channel-gssi-50400s-400mhz-antennas}{\$15,500} &
    8.1 kg &
    
    Mobile/hybrid\tnote{4} &
    No &
    6 / 6\\
    \midrule
    
    GPR + TDR~\cite{kang2025soil} &
    
    \href{https://www.geophysical.com/wp-content/uploads/2022/10/GSSI-UtilityScan-AdvancedSpecs.pdf}{13.8 W} &
    \href{https://dotsurveying.com/ground-penetrating-radar/gssi-utilityscan-350-hs-antenna}{\$9,500} &
    16.8 kg &
    
    Near Contact &
    No &
    7 / 0\tnote{5}\\
    \midrule
    
    GPR Spectral Analysis~\cite{cui2015application} &
    
    - &
    - &
    -&
    
    Near Contact &
    Partial\tnote{2} &
    42 / 106\\
    \midrule

    GPR + IC~\cite{Xu2026-MoistureCompEst}& 
    >10 W &
    \$25,097 &
    1.5 kg & 
    Near Contact &
    No & 
    168/132\tnote{6} \\

    \bottomrule
    \end{tabularx}
    
    \begin{tablenotes}
    \footnotesize
    \begin{multicols}{2}
    \item[1] No fixed distance, dependent on mount height
    \item[2] Performs test on field from which lab soil was collected
    \item[3] Datasets were labeled by an expert
    \item[4] Some scans from truck mounted GPR, others used custom mounts
    \item[5] Correlates GPR signal traits to $\varepsilon_r$ as validation
    \item[6] All collected from one nonagricultural field with a VWC $\in$ [6.5, 14.5]\% and SBD range $\in$ [1.7, 2.0] $\text{g/cm}^3$, supporting that the GOPHERS dataset is more diverse

    \end{multicols}
    \end{tablenotes}
    
    \end{threeparttable}
    \end{table*}
}

\section{Introduction}
Soil compaction has become a major threat to the sustainability of agriculture globally.
Soil compaction, \textcolor{black}{as can be measured by soil bulk density (SBD)}, hinders root development, impairs water infiltration, and diminishes a soil's capacity to support plant life~\cite{Nawaz2013, cambi2015impact}.


Degradation of soils globally has escalated over the past 60 years, largely due to the nearly nine-fold increase in the weight of agricultural machinery~\cite{Folger2022}.
Addressing compaction requires exploration of more sustainable soil management solutions.


Traditionally, compaction has been addressed by tillage, a practice where growers mechanically agitate the ground to loosen the soil.
Conventional tillage is problematic, as it deteriorates the soil health and increases erosion rates.
Site-specific tillage has been shown to reduce energy consumption and CO$_2$ emissions while sustaining long-term soil health~\cite{Shamal2016, Alaoui2018}.

Since the average U.S. farm spans 463 acres, conventional point-based soil compaction measurements, which rely on penetration resistance testing or soil core collection, are both expensive and laborious.
Additionally, compaction monitoring systems should track compaction patterns within individual fields over time while generalizing across different agricultural settings. 

Aerial and satellite imagery-based remote sensing techniques offer a less labor-intensive approach~\cite{li2023new, bansod2017comparision}, but suffer from limited spatial resolution and accuracy and may provide insights only after a growing season has ended.
Due to these limitations, there is growing interest in the exploration of new remote sensing methods for soil characterization.

Researchers have been exploring ground-penetrating radar (GPR) as a suitable means of subsurface sensing~\cite{2024Pathirana-EMIxGPRCompaction, wang2016experimental, abdelmawla2020application, Krajco2007, Josephson2019}.
Relative dielectric permittivity ($\varepsilon_r$), a proxy for soil compaction ~\cite{2024Pathirana-EMIxGPRCompaction},~\cite{abdelmawla2020application}, describes how a material responds to an electric field and influences the propagation speed of the radar waves.
Dielectric properties vary with soil type~\cite{gprarkansas2025soil}, affecting GPR responses and their relationships with both SBD and volumetric water content (VWC)~\cite{Budzen2024-SoilH2OBDDielectrics}.
Despite the close relationship between SBD and VWC, few GPR-based methods have explored incorporating VWC as a model input to predict subgrade density~\cite{Xu2026-MoistureCompEst}, and none, to our knowledge, have done so for agricultural soils.

Lastly, existing GPR-based soil sensing methods are both cost prohibitive~\cite{klotzsche2018measuring} and require close proximity to a soil's surface to maintain signal integrity~\cite{2024Pathirana-EMIxGPRCompaction, akinsunmade2021gpr, wang2016experimental}, limiting their practical adoption on farms today.

The \textbf{GOPHERS} system works towards a more practical radar-based SBD sensing framework, evaluating an off the ground, low-power UWB system on unseen sites, beyond the single-site validation of prior work, and testing when VWC helps.
We contribute the following:

\begin{itemize}
    \item \textbf{System Design}: Subsurface compaction sensing using a commodity UWB radar paired with an ML pipeline utilizing classical machine-learning methods.
    \item \textbf{Evaluations}: Development of principled baselines for evaluating zero-shot model transfer from controlled to in-situ\footnote{Datasets collected in field settings are collectively referred to as "in-situ".} environments with both similar and different soil types.
    \item \textbf{VWC Measurements}: Exploring the impacts of complementary VWC measurements for SBD prediction in agricultural soils under different conditions.
    \item \textbf{Dataset Diversity}: Models are evaluated on a diverse set of conditions --- a compaction range of 0.84--1.62 $\text{g/cm}^3$ and VWC range of 1.19--35.68\%, across two distinct soil types and three unique, in-situ soil conditions.
\end{itemize}


\section{Background and Related Work}


\subsection{Background}

Soil is a heterogeneous, multi-phase medium consisting of a mixture of solid mineral particles, liquid water, and air pores.
Soil compaction is characterized by microscopic reorganization and densification of these particles and gases, resulting in a close arrangement among them.
Resulting changes to the relative volumetric distributions of these components in a soil impact its bulk $\varepsilon_r$\footnote{As relayed by Topp's Equation~\cite{topp1980electromagnetic}, a foundational empirical formula used to determine volumetric water content (\(\theta _{v}\)) based on a soil's apparent dielectric permittivity ($\varepsilon_r$), 
$\varepsilon_r \approx 1$ for air~\cite{topp1980electromagnetic, ulaby1986microwave},
$\varepsilon_r \approx 80$ for water~\cite{stellini2023broadband},
and $\varepsilon_r \approx 3$--$5$~\cite{stellini2023broadband}
for common soil particles.%
}
The Complex Refractive Index Model (CRIM)~\cite{CRIM} outlines how the replacement of air-filled pore spaces with higher-dielectric solids or water changes the $\varepsilon_r$ of the soil matrix to leave a measurable signature in returned radar signals.


Radar signals respond to soil dielectric properties rather than bulk density directly, so SBD estimation using radar-based systems is confounded by VWC and other soil-dependent factors.
Dielectric behavior varies nonlinearly with moisture and is further affected by bulk density, texture, mineralogy, pore structure, salinity, and frequency~\cite{wang2016experimental, 2024Pathirana-EMIxGPRCompaction}.
Simple radar–SBD correlations may therefore be condition- and site-specific.
Radar-based SBD models should be evaluated using independent soils and experimental conditions that span the intended ranges of bulk density and VWC.




Traditional GPR systems are often bulky, expensive, and power intensive (Table~\ref{tab:compaction_sensing}). Interest in using UWB-based radar systems in agriculture has increased in recent years~\cite{Josephson2019} because they offer a lightweight, lower-power alternative with higher spatial resolution, despite their limitations in penetration depth.

\subsection{Related Work}
\label{sec: related work}
Radar-based methods for sensing soil compaction have been explored through signal representations in both time~\cite{akinsunmade2021gpr, wang2016experimental} and frequency domains~\cite{cui2015application, kang2025soil}.
Fused sensing modalities~\cite{2024Pathirana-EMIxGPRCompaction, kang2025soil} and a variety of estimator architectures~\cite{abdelmawla2020application, alzubaidi2024reliable, Xu2026-MoistureCompEst} have also been explored, as shown in \textcolor{black}{Table~\ref{tab:compaction_sensing}}.
Each report correlations between proxy variables and SBD above 0.7 and root mean squared error (RMSE) values below 0.15 $\text{g/cm}^3$.

While these methods show that radar signals can detect soil compaction, none have explored using commodity UWB radar systems for this purpose.
The generalizability of the methods used by each of these isolated works is also hard to confirm based on their lack of diversity and the limited number of ground truth soil samples.
Our work addresses this by presenting a dataset that is, to our knowledge, the most diverse seen in radar-based soil compaction sensing for agricultural studies.
Our feasibility study presents a distinct approach from previous works by exploring the use of known VWC measurements in predicting SBD within controlled settings and across soil types through zero-shot transfers from controlled-to-field settings.
Our hope is that a similar system can be deployed on existing agricultural platforms such as tractors and unmanned aerial systems (UASs).


\section{GOPHERS System and Data}

\subsection{Data Collection Methodology}
Radar scans were collected above soil of known bulk density and moisture content,
\begin{figure}[h]
    \centering
    \begin{subfigure}[b]{0.45\linewidth}
        \centering
        \includegraphics[width=\linewidth]{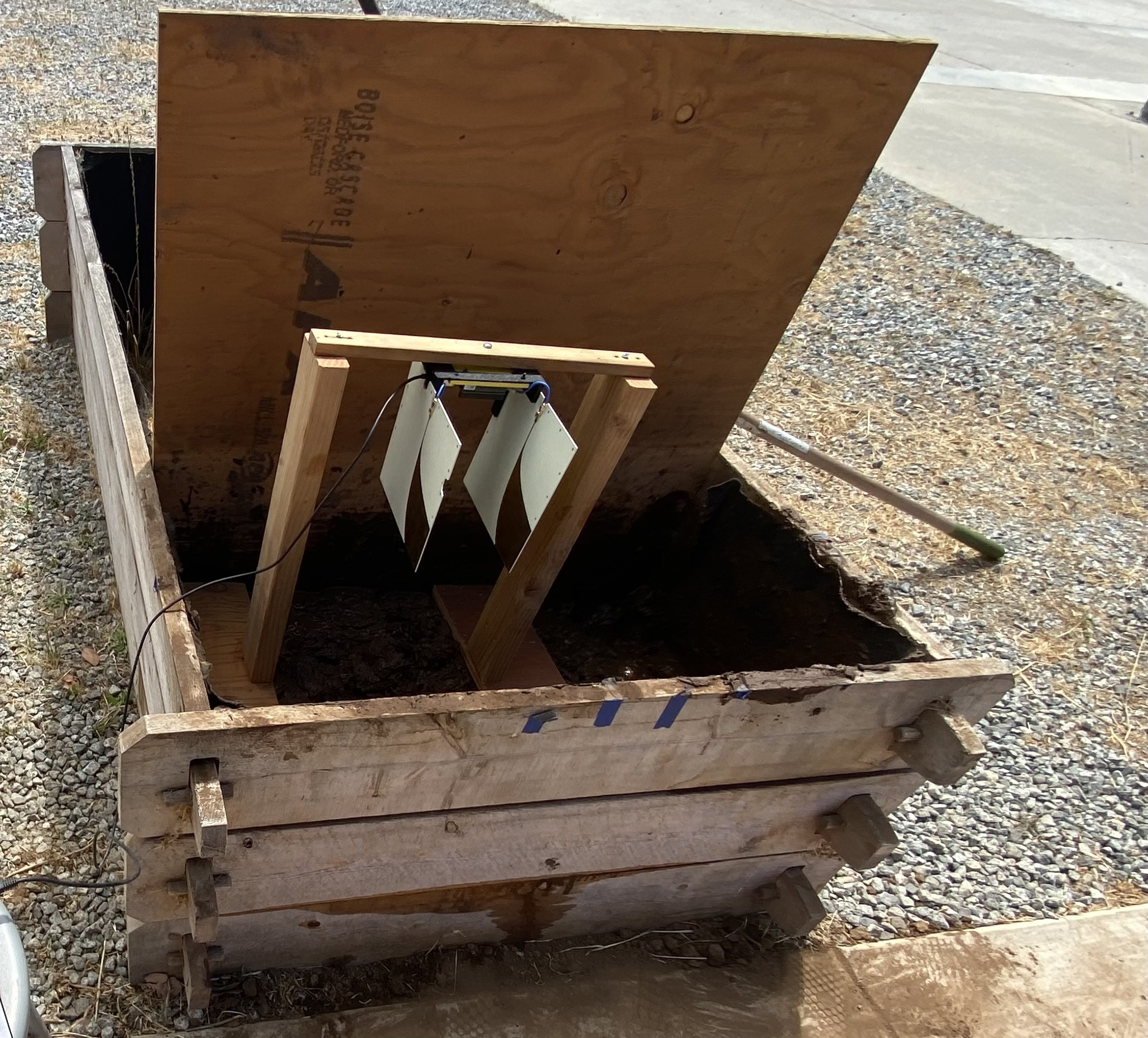}
        \subcaption[]{\label{fig:lab-test}}
        \label{fig:lab-test}
    \end{subfigure}
    \hspace*{\fill}
    \begin{subfigure}[b]{0.45\linewidth}
        \centering
        \includegraphics[width=\linewidth]{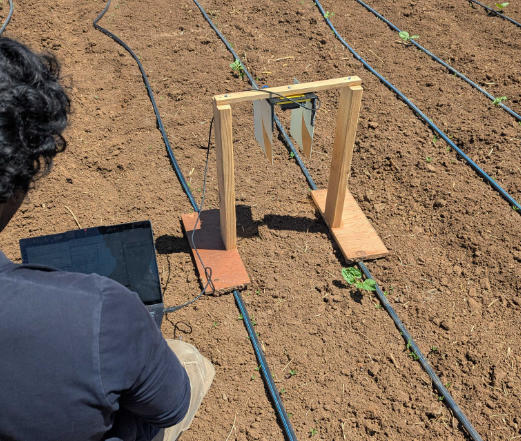}
        \subcaption[]{\label{fig:field-test}}
        \label{fig:field-test}
    \end{subfigure}
    \caption{(\subref{fig:lab-test}): Lab testing environment. (\subref{fig:field-test}): Field test set up. Radar data was collected with the same mount to maintain a consistent height across lab and field scans.}
    \label{fig:test-setup}
\end{figure} in both a controlled lab setting and two working farm plots, as shown in Figure~\ref{fig:test-setup}. All scans used a wooden mount at a constant elevation of 52 cm, a height determined by calculating the lateral clearance based on beam-width~\cite{Richards2014} to minimize the leakage of Tx-Rx energy at the desired sensing depth of 1 m. Bulk density ground truth and VWC data\footnote{Volumetric water content is calculated as
$\text{VWC} = (\text{GWC})\cdot(\rho_b/\rho_w)$,
VWC gives volume of water per unit bulk soil volume
(\(\mathrm{cm^3/cm^3}\)), GWC is the mass of water per unit
mass of oven-dry soil (\(\mathrm{g/g}\)), \(\rho_b\) is the
dry soil bulk density (SBD), and \(\rho_w\) is the density
of water.} were collected using the standard soil coring method and oven-dried for 24 hours.

\textbf{Laboratory Study}: Silty-loam lab soil was taken from the UCSC farm where the fallow (Field 1) and active (Field 2) sites are located. In addition, it was sieved and homogenized prior to tamping, altering both the bulk structure and porosity of the soil, while leaving mineral composition and texture unchanged. We achieved various density levels using a hand compacting tool at three different levels of volumetric water content (approx. 5\%, 20\%, 30\%).
Moisture levels were selected because soil $\varepsilon_r$ is highly moisture dependent, necessitating VWC as a controlled variable.
This yielded 65 radar scans and 39 validated cores as shown in Table~\ref{tab:samples-field}. 

\textbf{Field Survey}: Radar data was collected at one fallow and one active plot at \textbf{the UCSC Farm}.
To extend our testing, we collected data from a second farm (\textbf{Pie Ranch}, lockwood loam), located 30 miles away, to introduce textural variety.

Our multi-site design includes multiple scans, replicate cores, and samples from within- and cross-farm settings, enabling cross-site evaluation; to our knowledge, no dataset in Table~\ref{tab:compaction_sensing} has all three, simultaneously.

\begin{table}[t]
\centering
\begin{threeparttable}
\footnotesize
\caption{Descriptions of scans collected at each farm.}
\label{tab:samples-field}
\begin{tabular}{@{}lllrrll@{}}
\toprule
Site\tnote{1} & Plot & Tex.\tnote{2} & N & Cores & VWC Range (\%) & SBD range (g/cm$^3$) \\
\midrule
IL & Lab  & SL & 25 & 15 & 2.92--5.40 & 0.94--1.47 \\
IL & Lab  & SL & 25 & 15 & 11.22--26.84 & 1.03--1.62 \\
IL & Lab  & SL & 15 & 9 & 25.56--35.68 & 1.25--1.45 \\
A & Fallow  & SL & 8 & 8 & 1.19--1.96 & 0.84--1.24 \\
A & Tilled  & SL & 9 & 9 & 2.03--4.37 & 1.14--1.33 \\
B & Active  & L  & 9 & 3 & n/a\tnote{3} & 0.92--1.08 \\
\midrule
\multicolumn{2}{l}{\textbf{Total field}} & & \textbf{91} & \textbf{59} & \\
\bottomrule
\end{tabular}

\begin{tablenotes}
\setlength{\multicolsep}{0pt}
\footnotesize
\begin{multicols}{2}
\item[1] A = UCSC farm; B = Pie Ranch farm; IL = In-Lab
\item[2] SL = Silty-loam; L = Lockwood-loam.

\item[3] \textcolor{black}{Data limitation: VWC measurements were not retained.}
\end{multicols}
\end{tablenotes}
\end{threeparttable}
\end{table}

\subsection {Radar and Signal Preprocessing}

We use a radar-based on the Novelda NVA6100 impulse radar integrated circuit~\cite{NVA6100}, selected for its suitability for embedded sensing~\cite{Josephson2019}.
This chip has a center frequency of 2 GHz and a bandwidth of 3 GHz, which is low enough to improve depth penetration in moist soil, while maintaining a substantially smaller form factor (17.2 $\times$ 24.3 mm) than most traditional GPR units.

Resolving the fine-scale dielectric structures of soil motivates a millimeter-scale resolution target. The chip samples a single point of the return signal per emitted pulse by applying a programmable delay.
Radar frames are encoded with in-phase and quadrature (I/Q) components.
By demodulating these channels, we capture the impacts of $\varepsilon_r$ on both amplitude and phase of reflected signals.
The radar return for each range bin is  $x(t_i) = A \cdot r(t_i + \Delta_i)$ where $r(t)$ is the analog signal, $\Delta_i$ is the sampling delay for bin $i$, $A$ is a programmable digital-to-analog converter threshold for comparison, and $x(t_i)$ is the digitized output at bin $i \in [0, 511]$.
In our implementation, this process is performed for 160 slow-time frames (sampled at 16 fps over 10s) to form a full radar trace [$X \in \mathbb{R}^{512 \times 160}$]  \textcolor{black}{which captures spatially-resolved signal reflections over a 2 m window with mm-scale resolution.}

\textcolor{black}{To detect sub-surface features, the GOPHERS system first isolates surface reflections by detecting the range bin of the received signal's largest peak.}
\textcolor{black}{Then, time-of-flight and phase shifts at the boundaries between layers of differing dielectric properties (e.g. compacted vs. loose soil) are detected.}


\section{Training and Evaluation}
\label{sec: train and eval}

 
Each 512 $\times$ 160 radar trace contains a total of 81,920 features.
Directly regressing on these high-dimensional tensors risks overfitting~\cite{Raghu2020} and ignores domain knowledge embedded in the radar physics.


Before model use, each $X$ is therefore linearly transformed by principal component analysis (PCA) into a 16-member tensor given by $Z \in \mathbb{R}^{16}$.
These are paired with SBD targets for use by a support vector regression (SVR) model.

PCA was selected for feature extraction since it is well suited for reducing environmental noise, while SVR was used due to its ability to model nonlinear relationships using the kernel trick~\cite{li2025attitude}.
Both PCA and SVR both generalize well to problems with dataset sizes such as ours.




We compare model performance by RMSE relative to that of two baseline models:
\begin{itemize}
    \item A \textbf{training-set mean predictor baseline}, which tests whether a model has learned meaningful patterns beyond the typical density.
    \item A \textbf{moisture-only baseline}, or a linear regression model mapping soil VWC to SBD to test whether radar features add information beyond VWC. This baseline allows for comparison of model performance against a notable covariate as a predictor. This model is particularly useful in situations when evaluation targets are misaligned with training labels.
\end{itemize}

We also perform a study to isolate the effect of VWC on predictive performance.
Measured VWC (normalized by the training mean) is appended to each input vector, yielding a final input tensor $Z \in \mathbb{R}^{17}$.
Within this study, baseline models refer to those without VWC inputs ($Z \in \mathbb{R}^{16}$) with analogous model comparisons made as with other baselines.

Performance against baselines is represented both as RMSE ($\text{g/cm}^3$) and improvement over baseline is given by the ratio: $\text{Imp.} = \frac{\text{RMSE}_{\text{GOPHERS}}}{\text{RMSE}_{\text{BL}}}$ ($\text{RMSE}_{\text{GOPHERS}}$ and $\text{RMSE}_{\text{BL}}$ give the RMSEs of our model and a selected baseline model, respectively).
Improvement values of less than 1.0 indicate model performance that beats a baseline, while values greater than 1.0 indicate poor model performance relative to a baseline.

First, we test our model within the lab using cross-validation with three different held-out conditions (as described in Section~\ref{sec:UCSC}) to most-thoroughly test performance over a broad range of SBDs and VWCs.
Then, we evaluate our system in-situ using zero-shot transfer.



\section{Results}
\label{sec:results}

\subsection{Intra-domain study}
\label{sec:UCSC}

\begin{table}[h!]
\small
\centering
\caption{Intra-domain feasibility with/without VWC}
\label{tab:intra-domain}

\setlength{\tabcolsep}{6pt}
\renewcommand{\arraystretch}{1.05}

\begin{tabular}{l cc cc cc}
\toprule

\multirow{2}{*}{\textbf{Grouping}} &

\multicolumn{2}{c}{\textbf{Our Model RMSE}} &
\multicolumn{2}{c}{\textbf{Baseline RMSE}} \\

\cmidrule(lr){2-3}
\cmidrule(lr){4-5}

& \textbf{$-$VWC}
& \textbf{$+$VWC}
& \textbf{Mean}
& \textbf{Moist.} \\

\midrule

LORO
& 0.118
& 0.121
& 0.142
& 0.145 \\

LOMO
& 0.127
& 0.109
& 0.129
& 0.141 \\

5-Fold
& 0.108
& 0.109
& 0.131
& 0.129 \\

\bottomrule
\end{tabular}
\end{table}

Table~\ref{tab:intra-domain} gives model performance when trained and evaluated only on lab data (n=65; 13 tamping runs across 3 moisture regimes) under three conditions: (1) leave-one-run-out [LORO] (13 folds, 1 tamping run held out per fold), (2) leave-one-moisture-out [LOMO] (3 folds, 1 moisture regime held out per fold), and (3) 5-fold cross-validation.
In LOMO tests, however, models only marginally improved upon the mean-predictor (Imp=$0.98\times$).
Still, our model beats both baselines in all test conditions (see Table~\ref{tab:intra-domain}), \textbf{indicating its suitability for the regression task at hand}.

In the strictest test (LOMO), we observe a 0.86x drop in RMSE when VWC is included (without VWC: 0.1266~$\text{g/cm}^3$; with VWC: 0.1089~$\text{g/cm}^3$).
Predictive performance was reduced negligibly by the inclusion of VWC in LORO and 5-fold tests --- with RMSE increasing from 0.118 $\text{g/cm}^3$ to 0.121 $\text{g/cm}^3$ under LORO splits and from 0.108 $\text{g/cm}^3$ to 0.109 $\text{g/cm}^3$ under 5-fold splits.
Together, these results indicate that when predicting SBD in unseen moisture regimes (LOMO), adding VWC can improve performance where radar data alone cannot fully capture the effects of soil moisture.
In other cases (LORO + 5-fold), however, VWC makes a negligible difference because the radar data may already contain moisture-related information.

\subsection{Zero-Shot and Cross-Site Transfer}
\label{sec:pie-ranch}

\begin{table}[h!]
\centering
\small

\caption{Zero-shot transfers and cross-validation performance}
\label{tab:transfer_validation_results}

\begin{threeparttable}

\setlength{\tabcolsep}{3pt}
\renewcommand{\arraystretch}{1.05}

\begin{tabular}{@{}l c c c c@{}}
\toprule

\multirow{2}{*}{\textbf{Grouping}} &
\multicolumn{2}{c}{\textbf{Our Model RMSE}} &
\multicolumn{2}{c}{\textbf{Baseline RMSE}} \\

\cmidrule(lr){2-3}
\cmidrule(lr){4-5}

& \textbf{$-$VWC}
& \textbf{$+$VWC}
& \textbf{Mean}
& \textbf{Moist.} \\

\midrule

Lab $\rightarrow$ F1
& 0.207
& 0.228
& 0.319
& 0.277 \\

Lab $\rightarrow$ F2
& 0.065
& 0.060
& 0.122
& 0.083 \\

Lab $\rightarrow$ Pie Ranch
& 0.283
& n/a\tnote{1}
& 0.390
& n/a \\

\bottomrule
\end{tabular}

\begin{tablenotes}
\footnotesize
\item[1] Moisture-only baseline absent for Pie Ranch configuration due to data limitations.
\end{tablenotes}

\end{threeparttable}
\end{table}

Models perform better than the baselines in all zero-shot transfer studies (see Table \ref{tab:transfer_validation_results}).
For \textbf{Lab} $\to$ \textbf{Field 1} (fallow plot), our model beats both the baselines with an RMSE of 0.207 $\text{g/cm}^3$ (0.65x the mean-predictor, 0.75x the moisture-only baseline) observed.
In the case of \textbf{Lab} $\to$ \textbf{Field 2} (active plot), our model similarly improves on baselines (0.49x the mean-predictor, 0.73x the moisture-only baseline RMSEs).
For \textbf{Lab} $\to$ \textbf{Pie Ranch}, our model reduced RMSE by a factor of 0.72x relative to the baseline.


The use of VWC has site-dependent effects: performance improves by a factor of 0.92x for Field 2 (without VWC: 0.0654 $\text{g/cm}^3$, with VWC: 0.0603 $\text{g/cm}^3$), but worsens for Field 1 with a 1.1x increase in RMSE (without VWC: 0.207 $\text{g/cm}^3$, with VWC: 0.228 $\text{g/cm}^3$).


\section{Discussion and Future Work}

Overall, our preliminary study using the GOPHERS system lays the foundation for practical sensing using a UWB radar with comparable performance to traditional GPR platforms.
\textbf{(1) In-lab Testing}: Our model generalizes well relative to baselines across diverse tamping and moisture conditions within a controlled setting.
Within LORO and 5-fold cross-validation tests for controlled datasets, our model's improvements over baselines indicate its capability to generalize to unseen examples when compaction levels and moisture contents are independently provided during training.
In contrast, the marginal improvement seen in the LOMO test (without VWC inputs) affirms the confounding role of soil water content in radar-based compaction sensing.
This is further reinforced by the 0.86x improvement in model performance achieved in LOMO tests with the addition of VWC.
In the LORO and 5-fold studies, VWC provided less benefit: this is likely due to the system learning moisture information when provided examples with similar ranges of VWC.



\textbf{(2) Zero-shot Transfers}: Our system demonstrates the viability of using controlled data collection methods with homogenized soils for predicting SBD in different agricultural settings (fallow, active).
When applied to an active agricultural plot with the same soil type as used in training, our model performed well (0.49x improvement, with RMSE of 0.065 $\text{g/cm}^3$ reaching numerical parity with values as reported in literature~\cite{2024Pathirana-EMIxGPRCompaction}), since both VWC and SBD attributes of this test fall fully within training distributions.
When target conditions fall partially or fully outside of in-lab distributions, model performance dips but still beats both baselines: this is true when VWC falls fully outside of training ranges (i.e. 1.19 -1.96\% \textbf{Field 1}), when SBD is partially outside of training ranges (i.e. 0.84 - 0.92 $\text{g/cm}^3$ \textbf{Field 1} and \textbf{Pie Ranch}, resp.), and even with tests in different soil types (i.e. \textbf{Pie Ranch}).
However, it must be noted that absolute RMSE range remains high in such cases (i.e. 0.207 $\text{g/cm}^3$ for \textbf{Field 1} and 0.283 $\text{g/cm}^3$ for \textbf{Pie Ranch}).
The relatively high RMSE values demonstrate the limits of our approach to in-lab model development.

\textbf{(3) Model Limitations}: In the studied fallow plot, VWC showed minimal variation (1.2–2.0\%) and remained entirely below the laboratory training range.
In this very dry regime, permittivity may weakly respond to changes in water content\footnote{By differentiating Topp's Equation~\cite{topp1980electromagnetic} with respect to VWC ($\theta_v$), we can theoretically evaluate the relative impact of $\theta_v$ on $\varepsilon_r$ at different moisture contents: $\frac{d\varepsilon_r}{d\theta_v} = 9.3 + 292.0\theta_v -230.1(\theta_v)^2~, \theta_v \in (0.0,1.0)$. At $\theta_v =$ 0.02, $\varepsilon_r$ increases by 15; at $\theta_v =$ 0.2, $\varepsilon_r$ increases by 58.
}, providing the model with less useful moisture-based corrections.
This phenomenon must be explored in greater depth in future research before definitive conclusions regarding the use of VWC in dry soils can be established.

\textbf{(4) Future Work}: Our current preliminary studies have utilized known VWC measurements as inputs to the model.
A next step would be to directly estimate the relative permittivity, either directly from the radar traces or from hybrid in-ground approaches~\cite{Josephson2019}, for use in regression to reduce the invasiveness of current systems. 
Future works must also incorporate additional, diverse field sites into the training set to help define model boundary limits.
Furthermore, it would be valuable to incorporate other notable co-variates (texture, organic matter, etc.) into our framework to study the potential improvements offered by alternative sensing modalities for cross-site evaluations.

\section{Conclusion}
This work presents \textbf{GOPHERS}: a system that leverages commodity UWB radar and a PCA–SVR model to enable practical, non-contact soil-compaction sensing.
By utilizing data collected from a controlled study, our framework produces a model which can predict SBD more precisely than baseline models in-situ (best performance of 0.065 $\text{g/cm}^3$ RMSE).
For dissimilar soil types, we find that while our model's predictive RMSE is higher (0.283 $\text{g/cm}^3$), it still beats a naive baseline model, which may indicate adaptability.
A limited VWC addition study suggests that our model may gain information about SBD through the addition of VWC (LOMO, \textbf{Lab $\to$ Field 2}), but may be confounded by VWC in extremely dry conditions (1-2\% VWC) where VWC is less influential on bulk dielectric permittivity.
Both of these hypotheses require testing with larger, diverse datasets to validate their veracity.



\section{Acknowledgments}
We thank Assel Kembay and Prof. Jason Eshraghian for their guidance and support. This research was supported by Earth Futures Institute, Foundation for Food and Agriculture Research, and the Agricultural Experiment Station.

\bibliographystyle{ACM-Reference-Format}
\small
\bibliography{sample-base}

\end{document}